\documentclass[10pt,twocolumn,letterpaper]{article}

\usepackage[pagenumbers]{cvpr} 

\usepackage{multirow}
\usepackage{colortbl}
\usepackage{booktabs}
\usepackage{bbding}
\usepackage{fontawesome}
\usepackage{amssymb}
\usepackage{amsmath}
\usepackage{makecell}

\definecolor{bestcolor}{HTML}{1a7a3c}

\newcommand{\std}[1]{{\scriptstyle\pm#1}}

\usepackage[protrusion=true,expansion=false,tracking=true,kerning=true]{microtype}
\usepackage{enumitem}
\definecolor{findingframe}{gray}{0.55}
\definecolor{findingfill}{gray}{0.92}
\definecolor{pendingred}{RGB}{160,48,35}

\newcommand{\finding}[1]{\par\smallskip\noindent
\begingroup\setlength{\fboxsep}{5pt}\setlength{\fboxrule}{0.5pt}%
\fcolorbox{findingframe}{findingfill}{%
\parbox{\dimexpr\linewidth-2\fboxsep-2\fboxrule\relax}{\small
$\triangleright$~#1}}\endgroup\par\smallskip}

\definecolor{cvprblue}{rgb}{0.21,0.49,0.74}
\usepackage[pagebackref,breaklinks,colorlinks,allcolors=cvprblue]{hyperref}

\def\confName{CVPR}
\def\confYear{2027}

\title{Agreement in Disagreement:~\\Probing Consensus Across Vision Foundation Model Paradigms and Tasks}

\author{
Chinedu Nwoye
\and Alejandra Perez
\and Anita Rau
\and Jingpei Lu
\and Zhuohong He
\and Adam Schmidt
\quad Muhammad Abdullah Jamal
\quad Omid Mohareri\\[4pt]
\emph{Intuitive Surgical, USA}\\
{\small \url{https://nwoyecid.github.io/publications/vfm_disagreement}}
}

\begin{document}
\maketitle
\begin{abstract}
When five vision foundation models spanning four training objectives (masked reconstruction, language alignment, contrastive self-distillation, joint-embedding prediction) look at the same image, do they see the same thing?
We study this question across eight benchmarks, six experimental conditions, and over 680 controlled probe-training runs (each averaged over four seeds), arriving at three findings that challenge common assumptions. 
\textbf{First}, inter-model agreement is not a continuous quantity: it is binary-gated by training paradigm.
DINOv2-B and DINOv2-L share CKA$\,\approx\,$1.00 despite a $3.5\times$ parameter gap, while cross-paradigm pairs fall to 0.05.
An exhaustive pairwise analysis (all 10 pairs, 4 datasets) confirms that same-paradigm pairs \emph{always} reduce ensemble accuracy, while cross-paradigm pairs almost always improve it (35/36 positive, $p = 1.1\!\times\!10^{-5}$), closing a 16\,pp gap on CIFAR-100.
\textbf{Second}, inter-FM disagreement reliably indexes sample difficulty ($\rho$ up to $-0.48$), yet difficulty-based selection, including EL2N and forgetting scores, fails catastrophically at low label budgets (EL2N: 33.6\% vs.\ random 73.7\% on CIFAR-100 at 10\% labels): label efficiency turns out to be a coverage problem, not a difficulty problem.
\textbf{Third}, image-level FM agreement cannot detect spatial annotation errors (AUROC$\,\approx\,$0.50 across four segmentation datasets), and neither can Confident Learning, because global pooling discards the spatial resolution that boundary errors require.
These findings yield concrete guidelines: select ensemble members by paradigm diversity, label samples by geometric coverage, and audit spatial annotations at the patch level.
\end{abstract}

\section{Introduction}
\label{sec:intro}

The landscape of foundation models (FMs) today is genuinely heterogeneous.
DINOv2~\cite{oquab2023dinov2} learns through contrastive self-distillation, pushing similar images together in feature space while separating dissimilar ones.
MAE~\cite{he2022mae} learns through reconstruction, predicting masked patches from context and developing sensitivity to texture and local statistics.
CLIP~\cite{radford2021clip} aligns images to natural language, grounding representations in human-written descriptions.
{I-JEPA}~\cite{assran2023ijepa} predicts abstract patch embeddings in latent space without ever reconstructing pixels.
Each objective encodes a different prior about what matters in an image.

The natural question is whether these differences persist when the models meet shared data, or whether, as Huh \etal~\cite{huh2024platonic} conjecture, large-scale training gradually drives all models toward a common representation of reality.
We take this as an empirical question and study it systematically, placing five vision foundation models (VFMs) across four training paradigms on the same images and measuring how much they agree, where their agreement breaks down, and what that structure reveals about the data itself.

What we find reshapes how one should think about VFM diversity.
Agreement is not a continuous property that scales with model distance; it is gated by the training paradigm: two DINOv2 models at 3.5$\times$ different parameter counts are essentially the same model in the representation space (Centered Kernel Alignment (CKA) $\approx$ 1.00), while a DINOv2 and a MAE model of comparable size sit at CKA $\approx$ 0.14. 
This single observation has concrete practical consequences, which we trace across ensemble design, data curation, and annotation quality.
\begin{figure*}[t]
  \centering
  \includegraphics[width=\linewidth]{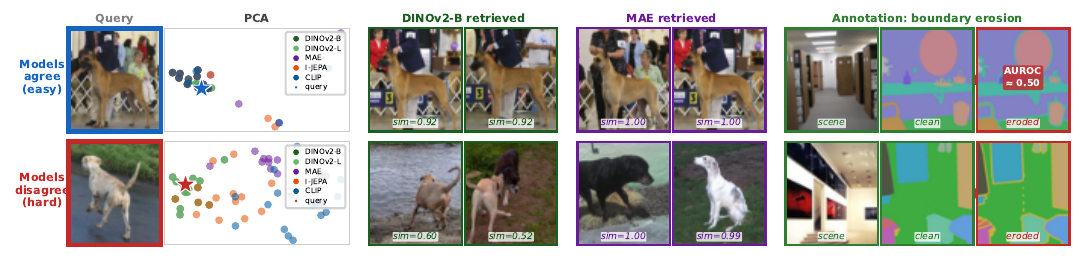}
  \caption{%
    \textbf{Three complementary views of inter-FM agreement and disagreement on real data.} Each row shows one query image alongside a PCA projection of all five models' retrieved neighborhoods, two sets of retrieved images, and one segmentation pair. 
    \emph{PCA (cols~2--3):}\ for each query, every FM retrieves its $K\!=\!15$ nearest neighbors in its own feature space; the union is projected to 2-D (PCA on DINOv2-B features) and color-coded by model. For the \textcolor{blue}{\textbf{easy}} query the five neighborhoods collapse into one tight cluster: every model agrees on what is semantically nearby in representation space. For the \textcolor{red}{\textbf{hard}} query the color groups scatter to different regions, revealing that disagreement is a structural property of the feature space, not a labeling artifact. 
    \emph{Retrieved images (cols~4--7):}\ DINOv2-B and MAE top-2 neighbors confirm the PCA picture: identical dog-show scenes for the easy query, visually distinct images for the hard query despite comparable within-model cosine similarities. 
    \emph{Annotation quality (cols~8--10, ADE20K):}\ clean segmentation mask alongside a boundary-eroded version. Although the degradation is clearly visible, image-level FM agreement remains at chance (AUROC\,$\approx\,$0.50 across four benchmarks): global pooling discards the spatial signal that boundary errors reside in.
  }
  \label{fig:qualitative}
\end{figure*}
Our findings can be summarized as follow:
\begin{enumerate}[leftmargin=*,topsep=2pt,itemsep=2pt]
\item \textbf{Agreement is paradigm-gated, not model-gated.}
Pairwise CKA between DINOv2-B and DINOv2-L exceeds 0.99 on every dataset; cross-paradigm CKA falls to 0.05--0.59.
A same-paradigm ensemble is representationally a single model, which directly explains why heterogeneous ensembles outperform homogeneous ones by up to 16\,pp on CIFAR-100.
Exhaustive pairwise concatenation confirms that same-paradigm pairs \emph{always} reduce accuracy, while cross-paradigm pairs almost always improve it ($p = 1.1 \times 10^{-5}$; Section~\ref{sec:findings:rq1}).

\item \textbf{Disagreement indexes difficulty, but not data-efficiency value.}
Per-sample inter-FM disagreement is a significant predictor of probe accuracy ($\rho$ up to $-0.48$, stable across seeds at $\rho = 1.00$), yet disagreement-based selection loses to geometric k-center diversity, as does every difficulty-based baseline (EL2N, forgetting scores), because label efficiency requires coverage, not difficulty.
Moreover, at low label budgets ($\leq$25\%), representation-level disagreement is a more reliable signal than prediction-level disagreement, since the latter depends on probe quality and degrades when probes are under-trained (Section~\ref{sec:findings:rq2rq3}).

\item \textbf{Image-level agreement cannot detect local annotation errors.}
Across four dense-prediction benchmarks, neither FM disagreement nor Confident Learning can detect boundary-erosion corruption in segmentation masks (AUROC$\approx$0.5), because global pooling aggregates away the spatial detail that boundary errors live in (Sec.~\ref{sec:findings:rq5}).
\end{enumerate}

\paragraph{Contributions.}
(i)~The first systematic pairwise CKA characterization of five diverse VFMs across eight datasets;
(ii)~an empirical demonstration that training paradigm, not scale, is the primary axis of representational diversity, together with an exhaustive pairwise complementarity analysis showing that same-paradigm pairs always hurt ensemble accuracy and CKA-greedy model selection reaches peak accuracy earliest;
(iii)~a clear dissociation between difficulty (which inter-FM disagreement captures well) and data-efficiency value (which geometric coverage captures better); and
(iv)~an information-theoretic account of when and why image-level FM agreement fails, confirmed by a Confident Learning comparison.
Full experimental details and additional results appear in the \textit{supplementary material}.

\section{Related Work}
\label{sec:related}

\paragraph{Diversity of vision foundation models.}
The models we study are products of fundamentally different learning pressures.
Contrastive methods such as SimCLR~\cite{chen2020simclr}, MoCo~\cite{he2020moco}, DINO~\cite{caron2021emerging}, and DINOv2~\cite{oquab2023dinov2} are rewarded for clustering semantically similar images; masked autoencoders~\cite{he2022mae} reconstruct missing pixels and develop sensitivity to texture and local structure; language-supervised models like CLIP~\cite{radford2021clip} align with human-written descriptions; and I-JEPA~\cite{assran2023ijepa} predicts abstract latent targets without pixel-level supervision.
Prior work documents that these objectives produce qualitatively different representations~\cite{kornblith2019cka,nguyen2021wide}, but systematic measurement of agreement \emph{across} paradigms on shared data, and its practical consequences, has remained open.

\paragraph{Representation similarity.}
Centered Kernel Alignment (CKA)~\cite{kornblith2019cka}, Singular Vector Canonical Correlation Analysis (SVCCA)~\cite{raghu2017svcca}, and Representational Similarity Analysis (RSA)~\cite{kriegeskorte2008rsa} are the standard instruments for comparing internal representations.
Prior studies have used CKA to track similarity across training stages~\cite{raghu2021vision} and within model families~\cite{nguyen2021wide}, but have not systematically examined five cross-paradigm VFMs at the scales we consider.
Our finding that same-paradigm CKA $\approx 1.00$ while cross-paradigm CKA falls to $0.05$ quantifies a representational gap larger than any reported in prior within-family comparisons.

\paragraph{The platonic representation hypothesis.}
Huh \etal~\cite{huh2024platonic} argue that models trained on larger data and more objectives converge toward a shared statistical model of reality.
Our findings are complementary rather than contradictory: within a training paradigm, convergence is already complete (CKA $=1.00$ for DINOv2-B and L), but across paradigms, substantial residual divergence remains.
If a platonic ideal exists, today's models have settled into paradigm-specific local attractors rather than a single global one, and the disagreement between those attractors carries real signal about sample difficulty.

\paragraph{Data-efficient learning and curriculum selection.}
Active learning~\cite{settles2009active} and coreset methods select informative subsets under label budgets.
Difficulty-based approaches, notably EL2N~\cite{paul2021sas} (gradient norms at early training epochs) and forgetting scores~\cite{toneva2018forgettable} (correct-to-incorrect prediction reversals), have become canonical baselines.
Geometry-based approaches such as Core-set~\cite{sener2018active} select samples by k-center to maximize spatial coverage; Sorscher \etal~\cite{sorscher2022beyond} show easy-sample pruning outperforms hard-sample selection at scale.
We benchmark inter-FM disagreement against both families and find that difficulty-based selection fails catastrophically at low label budgets on fine-grained tasks, while coverage succeeds.

\paragraph{Annotation quality and label noise.}
Confident Learning~\cite{northcutt2021} detects label errors from calibrated out-of-fold probability estimates; multi-annotator agreement approaches offer complementary image-level signals.
Both operate at the image level, as does our FM disagreement signal.
Our F4 finding shows that image-level signals, however well-calibrated, are fundamentally insufficient for detecting spatial boundary errors, since global pooling discards the sub-image locality that boundary corruption requires.

\paragraph{Ensemble diversity.}
It is well established that prediction diversity improves ensemble accuracy~\cite{lakshminarayanan2017simple,gontijo2021no,krogh1995neural}, and that functional diversity matters more than parameter perturbation~\cite{fort2019deep,zhou2021ensemble}.
We provide a representation-level mechanistic explanation: same-paradigm models are functionally one model (CKA $\approx 1.00$), and their ensemble contributes no independent evidence.

\section{Study Design}
\label{sec:measuring}

Before asking what inter-FM disagreement reveals about the data, we need a precise definition and measurement of agreement.
Two models can agree at very different levels of abstraction: they might organize images into the same local neighborhoods in feature space (and yet make different classification decisions), or they might assign the same predicted label (even though their internal representations look nothing alike).
We therefore measure agreement at two complementary levels and combine them into per-sample disagreement scores that drive subsequent experiments.

\subsection{Measuring Representation-Level Agreement}

\paragraph{k-Nearest Neighbor (kNN) agreement.}
Two models agree on a sample's \emph{local context} if they retrieve the same neighbors for it.
Given feature matrices $\mathbf{X}, \mathbf{Y} \in \mathbb{R}^{N \times D}$ from two models on the same $N$ images, the $k$-nearest-neighbor agreement is the mean Jaccard similarity of their neighbor sets:
\begin{equation}
  \mathcal{A}_{\text{kNN}}(\mathbf{X}, \mathbf{Y}) =
  \frac{1}{N} \sum_{i=1}^{N}
  \frac{|\mathcal{N}_k^X(i) \cap \mathcal{N}_k^Y(i)|}
       {|\mathcal{N}_k^X(i) \cup \mathcal{N}_k^Y(i)|},
\end{equation}
where $\mathcal{N}_k^X(i)$ is the set of $k$ nearest neighbors of image $i$ under model $X$.
A score of 1 means the models retrieve identical neighbors for every sample;
0 means no overlap whatsoever.
We use $k = 20$ throughout and compute kNN using Facebook AI Similarity Search (FAISS)~\cite{johnson2019faiss} GPU exact search, keeping the computation tractable at $N = 50\,000$.

\paragraph{Linear Centered Kernel Alignment (CKA).}
Where kNN measures local neighborhood agreement, CKA~\cite{kornblith2019cka} measures \emph{global} alignment: whether the two models' full representation spaces are related by a linear transformation:
\begin{equation}
  \text{CKA}(\mathbf{X}, \mathbf{Y}) =
  \frac{\|\mathbf{X}^\top \mathbf{Y}\|_F^2}
       {\|\mathbf{X}^\top \mathbf{X}\|_F \cdot \|\mathbf{Y}^\top \mathbf{Y}\|_F},
\end{equation}
where features are mean-centered.
CKA = 1.00 means the two spaces are linearly isomorphic, not just similar in neighborhood structure, but equivalent in geometry.
We use the feature-space formulation to avoid the $N \times N$ Gram matrix, running in $O(ND^2)$ and remaining feasible at ImageNet scale; we subsample 5\,000 images for large datasets.

\paragraph{Representational Similarity Analysis (RSA).}
As a third, geometry-agnostic check, we compute RSA~\cite{kriegeskorte2008rsa} as the Spearman correlation between the pairwise distance matrices of two feature spaces (subsampled at 2\,000 images).
Across experiments, RSA rankings are consistent with CKA; we report CKA as the primary metric because it has a cleaner interpretation at the extremes.

\subsection{Measuring Prediction-Level Agreement}

\paragraph{Linear probe agreement.}
We train a single linear probe per model on frozen features and measure prediction-level agreement as the fraction of probes that correctly classify each image.
Disagreement for image $i$ is then formalized as $1 - \frac{1}{M}\sum_{m=1}^{M} \mathbf{1}[\hat{y}_m(i) = y_i]$, where $M$ is the number of models.
Unlike representation-level scores, this signal depends on probe quality and therefore on label availability, a distinction that becomes important in our third finding, F3.

\subsection{Measuring Signal Fusion, Disagreement Scores}

For experiments that require a single per-sample score, we aggregate the two levels via a weighted sum whose weights are set once on a 10\% held-out split of the training data and reused across all runs.
This fused score drives data selection (Exp.~3) and difficulty characterization (Exp.~2).

\paragraph{Stability.}
A key property of representation-level scores is that they derive entirely from fixed FM features; no training randomness enters.
Empirically, the Spearman correlation between fused scores computed on four independent seeds is $\rho = 1.00$ on all datasets.
Disagreement is a property of the \emph{sample}, not of training noise, and this stability is what makes it meaningful as a data-curation signal.

\subsection{Foundation Models}
\label{sec:models}

We select five VFMs representing four distinct training paradigms (Table~\ref{tab:models} in Appendix~\ref{suppl:models}):
DINOv2-B \& DINOv2-L~\cite{oquab2023dinov2} (discriminative SSL, ViT-B/14 at 86M \& ViT-L/14 at 307M params), MAE~\cite{he2022mae} (generative SSL, ViT-B/16, 86M), I-JEPA~\cite{assran2023ijepa} (joint-embedding prediction, ViT-H/14, 632M), and CLIP~\cite{radford2021clip} (language-supervised, ViT-B/32, 151M).
Two models share the DINOv2 paradigm at different scales, allowing us test directly whether scale within a paradigm produces meaningfully different representations (Section~\ref{sec:findings:rq1}).

\subsection{Datasets}

We cover four classification scales: CIFAR-10 and CIFAR-100~\cite{krizhevsky2009cifar} (10 and 100 classes, 60K images each), ImageNet-100~\cite{tian2020cmc} and ImageNet-1K~\cite{deng2009imagenet} (100 and 1,000 classes, 131K and 1.33M images respectively).
The progression from 10 to 1,000 classes lets us track how agreement patterns shift as the discrimination task becomes finer-grained.
For annotation-quality experiments we additionally use four dense-prediction datasets: ADE20K~\cite{zhou2017ade20k} (20K), Pascal Context~\cite{mottaghi2014pascal} (5.3K), COCO-Stuff~\cite{caesar2018cocostuff} (118K), and LVIS~\cite{gupta2019lvis} (100K), each with segmentation masks subject to synthetic boundary corruption.
All features are pre-extracted and cached; no model is trained end-to-end.


\begin{table}[t]
\centering\scriptsize
\setlength{\tabcolsep}{2.5pt}
\caption{Summary of experimental conditions and their findings.}
\label{tab:exps}
\resizebox{\linewidth}{!}{%
\begin{tabular}{cllc}
\toprule \bf
Exp. & \bf Setting &\bf Research question &\bf Finding \\
\midrule
1  & CKA + ensemble ablation & Is agreement paradigm-dependent? & F1 \\
1b & Pairwise concatenation  & Does CKA predict ensemble value? & F1b \\
2  & Agreement vs.\ accuracy & Does disagreement index difficulty? & F2 \\
3  & Low-label selection     & Does disagreement guide data curation? & F3 \\
   & \quad + repr.\ vs.\ pred.\ signals & \quad Which signal level is more reliable? & F3b\\
4  & Annotation error detection & Can agreement detect label noise? & F4 \\
\bottomrule
\end{tabular}}
\end{table}

\subsection{Experimental Protocol}

The study spans six experimental conditions, each addressing a distinct question about inter-FM agreement (Table~\ref{tab:exps}). Unless stated otherwise, all results are averaged over four seeds with standard deviation reported as error bars.

\paragraph{Linear probing.}
All classification results use a linear probe on frozen FM features.
We deliberately avoid fine-tuning and nonlinear heads to isolate what the features themselves encode, independent of task-head capacity.

\paragraph{Ensemble configurations.}
Exp.~1 compares a \emph{homogeneous} ensemble (three DINOv2-scale variants: ViT-S/14, ViT-B/14, ViT-L/14) against a \emph{heterogeneous} ensemble (all five models from four paradigms).
The comparison is designed to hold model count roughly constant while varying paradigm diversity.

\paragraph{Annotation corruption.}
For Exp.~4 we synthetically corrupt ground-truth segmentation masks by eroding boundaries at three rates (5\%, 10\%, 20\% of boundary pixels) and ask whether the image-level FM disagreement score ranks corrupted images above clean ones. AUROC is the primary evaluation metric.

\section{Empirical Findings}
\label{sec:findings}

\begin{figure*}[ht]
  \centering
  \includegraphics[width=0.85\linewidth]{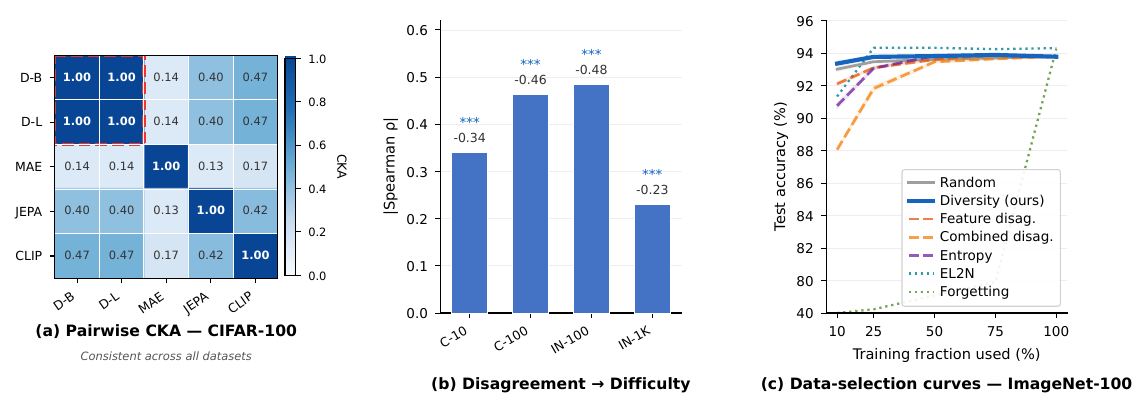}
  \caption{%
    \textbf{Overview of three central findings.}
    \textbf{(a)}~Pairwise CKA on CIFAR-100; same-paradigm pair highlighted
    (red dashed box).
    \textbf{(b)}~$|$Spearman~$\rho|$ between inter-FM disagreement and probe
    error rate per dataset (all $p < 10^{-61}$).
    \textbf{(c)}~Probe accuracy vs.\ training fraction on ImageNet-100
    (4 seeds averaged); dotted lines are difficulty-based baselines
    (EL2N~\cite{paul2021sas}, forgetting~\cite{toneva2018forgettable}).
  }
  \label{fig:overview}
\end{figure*}

\begin{table}[tbp]
\centering\small
\setlength{\tabcolsep}{3pt}
\caption{Probe accuracy by ensemble composition on CIFAR-100
(mean$\pm$std, 4 seeds). The best pair is the most CKA-distant one.}
\label{tab:exp4}
\resizebox{0.8\columnwidth}{!}{
\begin{tabular}{llr}
\toprule
Size & Models & CIFAR-100 \\
\midrule
2 & DINOv2-B + MAE (CKA=0.14) & $\mathbf{76.8\std{0.3}}$ \\
2 & DINOv2-B + CLIP (CKA=0.47) & $75.4\std{0.3}$ \\
2 & DINOv2-B + DINOv2-L (CKA=1.00) & $73.8\std{0.3}$ \\
3 & DINOv2-B + MAE + CLIP & $75.9\std{0.2}$ \\
5 & All five models & $76.3\std{0.2}$ \\
\bottomrule
\end{tabular}}
\end{table}

\paragraph{F1: Agreement is paradigm-gated, not model-gated.}\label{sec:findings:rq1}

Figure~\ref{fig:overview}(a) presents pairwise CKA on CIFAR-100; results on CIFAR-10 and ImageNet-100 follow the same pattern (full matrices for all datasets in Appendix~\ref{suppl:cka}).
DINOv2-B and DINOv2-L are, in representational terms, \emph{the same model} (CKA = 1.00) despite a 3.5$\times$ parameter gap.
Scale within a paradigm introduces  no additional representational diversity: the two DINOv2 models retrieve virtually the same 20 nearest neighbors for any given image, while DINOv2-B and MAE share almost none (kNN Jaccard consistently below 0.1).
MAE's generative pretext, reconstructing masked patches, attends to texture and local statistics that the other objectives discard, placing it farthest from all other models  (Figure~\ref{fig:geometry}). Solo probe accuracies for all models are reported in Appendix~\ref{suppl:solo}; qualitative neighborhood projections in Appendix~\ref{suppl:qualitative}; visual evidence across all findings in Appendix.~\ref{suppl:qualitative_vis}.

\finding{An ensemble of DINOv2-B and DINOv2-L is functionally a single-model system. Cross-paradigm diversity, not cross-scale diversity, is what makes FM ensembles informative.}

\begin{figure}[ht]
  \centering
  \includegraphics[width=\linewidth]{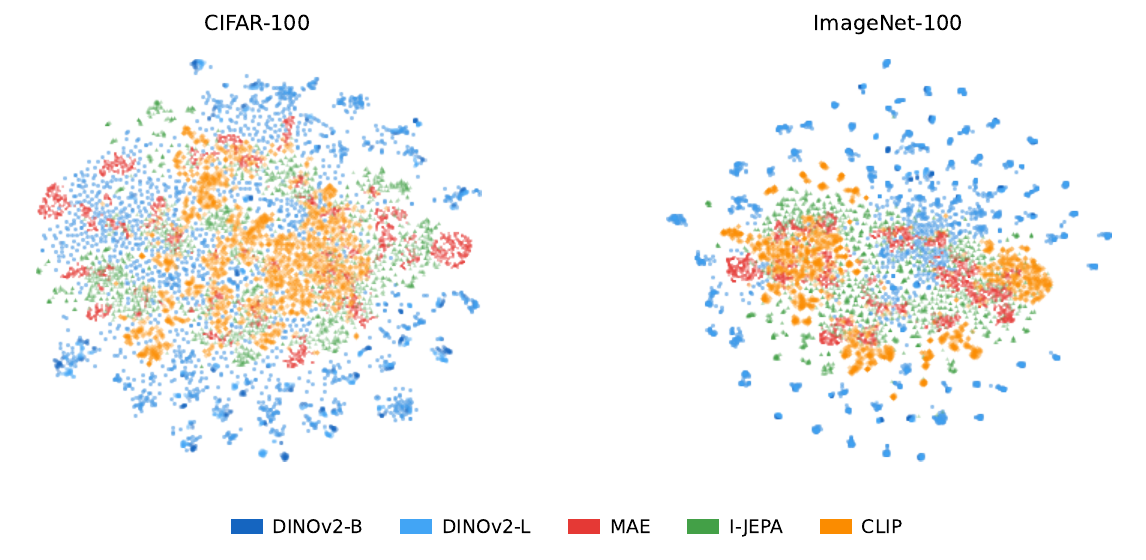}
  \caption{%
    \textbf{FM representation geometry (t-SNE, 2000 test samples per model).}
    \textit{Each color is one model. 
    }
  }
  \label{fig:geometry}
\end{figure}

This insight directly accounts for the ensemble results in Tables~\ref{tab:exp4} and~\ref{tab:exp5}.
The homogeneous ensemble (three DINOv2 scale variants) achieves only 60.6\% on CIFAR-100, \textbf{\textit{15.7\,pp below}} the heterogeneous ensemble: three copies of effectively the same representation add nothing.
In the controlled ablation of Table~\ref{tab:exp4}, swapping MAE (CKA = 0.14) for DINOv2-L (CKA = 1.00) drops the best pair from 76.8\% to 73.8\%.
It is the \emph{first} cross-paradigm partner that matters most; adding further models brings diminishing returns.

\begin{figure}[t]
  \centering
  \includegraphics[width=\linewidth]{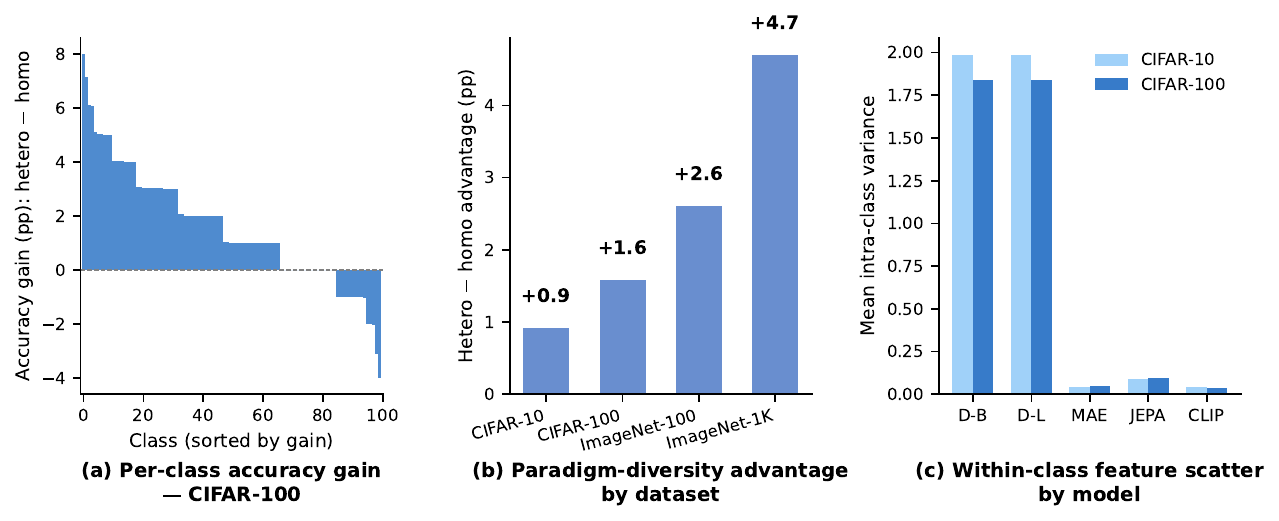}
  \caption{%
    \textbf{Anatomy of the paradigm-diversity gap.}
    \textbf{(a)}~Per-class probe accuracy gain (heterogeneous $-$ homogeneous)
    on CIFAR-100, sorted by gain.
    \textbf{(b)}~Mean gain per dataset.
    \textbf{(c)}~Mean within-class feature variance per model on CIFAR-10 and
    CIFAR-100.
  }
  \label{fig:asymmetry}
\end{figure}

\textit{Why is the gap largest on CIFAR-100?}
With only 10 broad categories, a single model's features generalize well enough that same-paradigm redundancy goes largely unnoticed.
At 100 fine-grained classes, paradigm-specific biases become decisive:
DINOv2's contrastive objective emphasizes semantic cluster structure over local textures, producing correlated errors on classes that require texture sensitivity (e.g.\ animal sub-species, food categories).
MAE, trained via pixel reconstruction, captures precisely this texture information, which no DINOv2 model at any scale could provide.
Figure~\ref{fig:asymmetry} confirms that the per-class accuracy gain is concentrated in the top-20 hardest classes ($\geq$3\,pp each), while easy classes with strong semantic cues show little change.
On ImageNet-1K the 1{,}000-way taxonomy reintroduces fine-grained distinctions, and the gap widens again ($+4.7$\,pp).

\begin{table}[t]
\centering\small
\setlength{\tabcolsep}{4pt}
\caption{Results on heterogeneous vs.\ homogeneous FM ensemble (\%, mean$\pm$std; 4 seeds, ImageNet-1K: 2).}
\label{tab:exp5}
\resizebox{0.9\columnwidth}{!}{
\begin{tabular}{lccr}
\toprule
Ensemble & \makecell{Homogeneous\\(3$\times$DINO)} & \makecell{Heterogeneous\\(5 models)} & $\Delta$ \\
\midrule
CIFAR-10 & $91.5\std{0.2}$ & $94.1\std{0.1}$ & $+2.6$ \\
CIFAR-100 & $60.6\std{0.3}$ & $76.3\std{0.2}$ & $+\mathbf{15.7}$ \\
ImageNet-100 & $91.3\std{0.1}$ & $93.9\std{0.1}$ & $+2.6$ \\
ImageNet-1K & $71.1\std{0.0}$ & $\mathbf{75.8\std{0.0}}$ & $+4.7$ \\
\bottomrule
\end{tabular}}
\end{table}

\begin{figure}[t]
  \centering
  \includegraphics[width=0.9\linewidth]{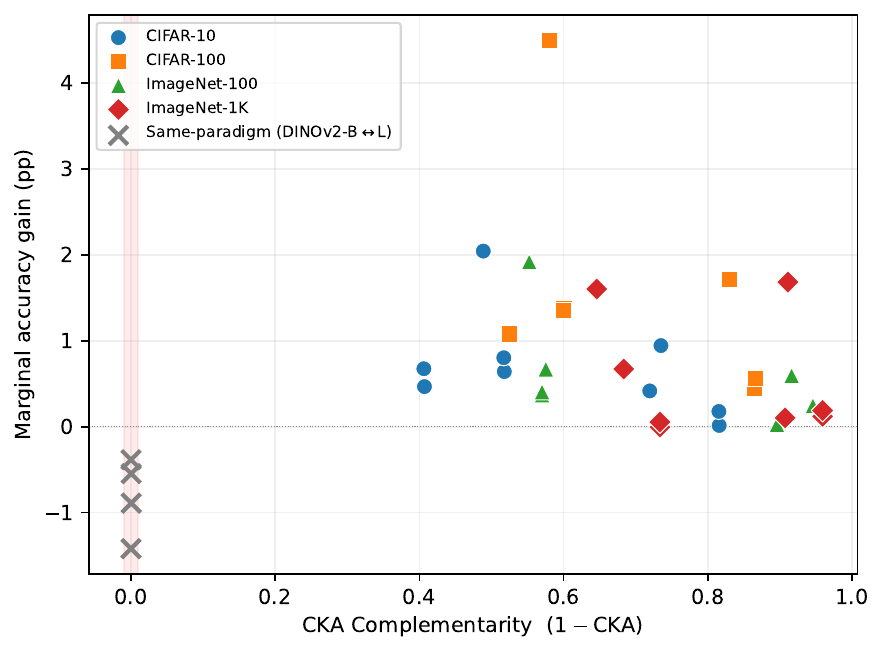}
  \caption{%
  \textbf{Pairwise ensemble complementarity.} Each point is one model pair on one dataset. Grey crosses mark the same-paradigm pair (DINOv2-B/L), which always hurts; colored markers are cross-paradigm pairs, which help in 35/36 cases.
    }  
  \label{fig:complementarity}
\end{figure}

\paragraph{F1b: Quantifying pairwise complementarity.}
To quantify how CKA relates to ensemble value, we train a linear probe on the concatenated features of every model pair ($\binom{5}{2} = 10$ pairs) across all four datasets (4 seeds each, 160 runs total) and measure the marginal accuracy gain $\Delta = \text{Acc}(m_i \oplus m_j) - \max(\text{Acc}(m_i), \text{Acc}(m_j))$.
The split is clean and binary (Figure~\ref{fig:complementarity}, Table~\ref{tab:complementarity}):
the four same-paradigm points (grey) all sit below zero ($-0.4$ to $-1.4$\,pp, worsening with task granularity), while 35 of 36 cross-paradigm points are positive (Mann--Whitney $p = 1.1 \times 10^{-5}$).
Among the cross-paradigm pairs, the most valuable is not the most CKA-distant but the one combining paradigm diversity with strong solo performance:
I-JEPA\,$+$\,CLIP yields the largest gain on every dataset (up to $+4.5$\,pp on CIFAR-100) despite a moderate CKA of $0.35$--$0.51$.
Representational distance is thus a necessary condition for ensemble value, but among cross-paradigm pairs, individual model quality modulates the gain.

\begin{figure}[t]
  \centering
  \includegraphics[width=\linewidth]{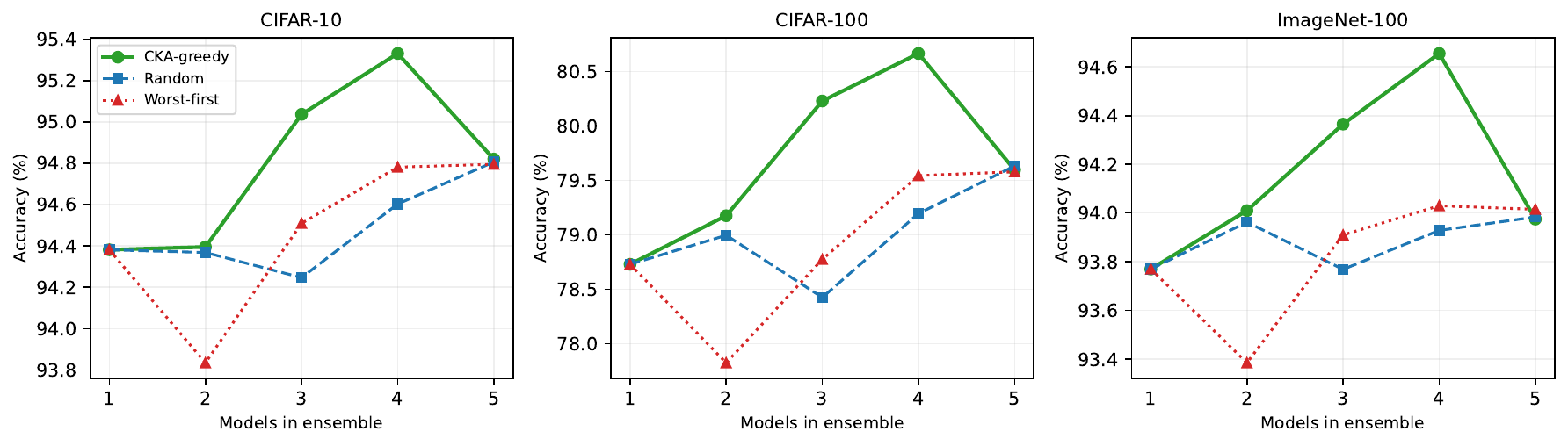}
  \caption{%
    \textbf{Greedy model selection.}
    Probe accuracy as models are added one at a time under three orderings: CKA-greedy (green) adds the most distant model first, worst-first (red) adds the most similar, and random (blue) averages four permutations. The CKA-greedy peaks 1--2 steps earlier on every dataset.
  }
  \label{fig:greedy}
\end{figure}

To test whether CKA can guide practical model selection, we run a greedy experiment: starting from the best solo model, we add models one at a time under three orderings.
\emph{CKA-greedy} always picks the model with the lowest CKA to the current ensemble (i.e.\ the most representationally distant);
\emph{worst-first} picks the most similar; and \emph{random} averages over all remaining orderings.
Figure~\ref{fig:greedy} shows the result across three datasets.
CKA-greedy reaches peak accuracy at $k{=}3$--$4$ models, one to two steps before the alternatives, on every dataset.
Worst-first actually \emph{dips} at $k{=}2$ (adding the redundant same-paradigm model first), recovering only once cross-paradigm partners are eventually included.
All three strategies converge at $k{=}5$ because every model is present (full numerical results in Appendix~\ref{suppl:greedy}).

\begin{table}[t]
\centering\small
\setlength{\tabcolsep}{3pt}
\caption{Marginal accuracy gain $\Delta$ (pp) from pairwise feature
concatenation across all $\binom{5}{2}=10$ pairs (mean over 4 seeds).
Same-paradigm pair in grey; best cross-paradigm pair per dataset in bold.}
\label{tab:complementarity}
\resizebox{\columnwidth}{!}{
\begin{tabular}{lcccc}
\toprule
Pair & CIFAR-10 & CIFAR-100 & ImageNet-100 & ImageNet-1K \\
\midrule
\textcolor{gray}{Dv2-B\,$+$\,Dv2-L} & \textcolor{gray}{$-0.6$} & \textcolor{gray}{$-0.9$} & \textcolor{gray}{$-0.4$} & \textcolor{gray}{$-1.4$} \\
\addlinespace[2pt]
Dv2-B\,$+$\,MAE      & $+0.0$ & $+0.4$ & $+0.2$ & $+0.1$ \\
Dv2-B\,$+$\,I-JEPA   & $+0.6$ & $+1.4$ & $+0.4$ & $\pm 0.0$ \\
Dv2-B\,$+$\,CLIP     & $+0.5$ & $+1.1$ & $+0.7$ & $+0.7$ \\
Dv2-L\,$+$\,MAE      & $+0.2$ & $+0.5$ & $+0.3$ & $+0.2$ \\
Dv2-L\,$+$\,I-JEPA   & $+0.8$ & $+1.4$ & $+0.4$ & $+0.1$ \\
Dv2-L\,$+$\,CLIP     & $+0.7$ & $+1.1$ & $+0.7$ & $+0.7$ \\
MAE\,$+$\,I-JEPA     & $+0.4$ & $+0.6$ & $+0.0$ & $+0.1$ \\
MAE\,$+$\,CLIP       & $+0.9$ & $+1.7$ & $+0.6$ & $+1.7$ \\
\textbf{I-JEPA\,$+$\,CLIP} & $\mathbf{+2.0}$ & $\mathbf{+4.5}$ & $\mathbf{+1.9}$ & $\mathbf{+1.6}$ \\
\bottomrule
\end{tabular}}
\end{table}

\finding{Same-paradigm pairs always reduce accuracy ($\Delta < 0$);
cross-paradigm pairs almost always improve it (35/36 positive,
$p = 1.1 \times 10^{-5}$).
CKA complementarity is a necessary condition for ensemble value, and
CKA-greedy model selection reaches peak accuracy earliest.}

\paragraph{F2: Disagreement tracks difficulty.}\label{sec:findings:rq2rq3}

F1 established that cross-paradigm disagreement is structurally meaningful.
We next ask whether it is also \emph{semantically} meaningful: do samples that
models disagree on tend to be harder?
We correlate per-sample inter-FM disagreement with per-sample probe accuracy
across all four datasets (Table~\ref{tab:exp_d}).
It does: $\rho$ ranges from $-0.34$ (CIFAR-10) to $-0.48$
(ImageNet-100), strengthening with task granularity as paradigm-specific blind
spots become more consequential.
The slight weakening at ImageNet-1K ($\rho = -0.23$) likely reflects greater
inter-class diversity diluting any single model's systematic failures.

\begin{table}[t]
\centering\small
\setlength{\tabcolsep}{10pt}
\caption{Spearman $\rho$: inter-FM disagreement vs.\ probe error rate (all $p < 10^{-61}$).}
\label{tab:exp_d}
\resizebox{\linewidth}{!}{
\begin{tabular}{lrr}
\toprule
Dataset & $\rho$ & Direction \\
\midrule
CIFAR-10      & $-0.34$ & high disagree $\to$ high error \\
CIFAR-100     & $-0.46$ & high disagree $\to$ high error \\
ImageNet-100  & $-0.48$ & high disagree $\to$ high error \\
ImageNet-1K   & $-0.23$ & high disagree $\to$ high error \\
\bottomrule
\end{tabular}}
\end{table}

\finding{Inter-FM disagreement is a statistically significant proxy for
per-sample difficulty. It is also perfectly stable across seeds ($\rho = 1.00$)
since it derives from fixed FM representations, not from training randomness.}

\paragraph{F3: Difficulty is not what data-efficient learning needs.}
F2 shows that disagreement reliably identifies hard samples.
The natural follow-up is whether selecting those hard samples for labelling
improves data efficiency.
It does not.
Disagreement-based sample selection consistently underperforms geometric
k-center diversity (Table~\ref{tab:exp3}), which selects samples to maximise
coverage of the representation space rather than to concentrate on hard ones.
At 10\% labels, diversity reaches 93.3\% on ImageNet-100 versus 90.5\% for
the best disagreement-based selector, a 2.8\,pp gap that persists across
datasets.

\begin{table}[t]
\centering\small
\setlength{\tabcolsep}{5pt}
\caption{Probe accuracy at 10\% label budget (mean$\pm$std, 4 seeds).}
\label{tab:exp3}
\resizebox{\linewidth}{!}{
\begin{tabular}{lrrr}
\toprule
Selector & CIFAR-10 & CIFAR-100 & ImageNet-100 \\
\midrule
Random                  & $93.0\std{0.2}$ & $73.7\std{0.3}$ & $93.0\std{0.1}$ \\
Loss (high)             & $28.9\std{2.1}$ & $72.1\std{0.8}$ & $64.4\std{0.6}$ \\
EL2N~\cite{paul2021sas}            & $93.2\std{0.1}$ & $33.6\std{0.2}$ & $91.3\std{0.1}$ \\
Forgetting~\cite{toneva2018forgettable} & $89.6\std{0.3}$ & $51.2\std{0.3}$ & $37.6\std{0.5}$ \\
FM Disagreement         & $91.4\std{0.4}$ & $71.2\std{0.5}$ & $90.5\std{0.3}$ \\
Repr. Disagreement      & $91.8\std{0.3}$ & $71.5\std{0.4}$ & $90.9\std{0.2}$ \\
\textbf{Diversity}      & $\mathbf{93.3\std{0.2}}$ & $\mathbf{74.1\std{0.4}}$ & $\mathbf{93.4\std{0.1}}$ \\
\bottomrule
\end{tabular}}
\end{table}

\finding{FM disagreement identifies \emph{which} samples models find hard,
but data-efficient learning needs samples that \emph{cover} the representation
space. These objectives are distinct, and coverage wins.}

The failure of difficulty-based selectors is not marginal: it is catastrophic
at low label budgets.
EL2N~\cite{paul2021sas} drops to 33.6\% on CIFAR-100 at 10\% labels, well
\emph{below} random (73.7\%), because selecting the hardest samples fills the
labelled set with boundary cases while leaving common visual patterns
unrepresented.
Forgetting scores~\cite{toneva2018forgettable} collapse to 37.6\% on
ImageNet-100 for the same reason.
Geometric k-center coverage avoids this trap by enforcing that every region
of representation space has at least one labelled anchor.

A related practical question is whether the \emph{level} at which
disagreement is measured matters for these selection tasks.
Table~\ref{tab:exp6} compares representation-level and prediction-level
signals across label budgets on CIFAR-100.
At 10\% labels, representation-level disagreement leads prediction-level
by 1.8\,pp (72.1\% vs.\ 70.3\%); the gap closes by 50\% labels.
The reason is that prediction-level signals depend on probe quality, which degrades when labels are scarce, while representation-level scores derive from frozen features and carry no such confound.
When labels are abundant and probes well-calibrated, the two signal levels converge (\textbf{F3b}), and a combined score marginally outperforms either alone.

\begin{table}[t]
\centering\small
\setlength{\tabcolsep}{6pt}
\caption{Probe accuracy by signal type and label fraction on CIFAR-100
(mean$\pm$std, 4 seeds).}
\label{tab:exp6}
\resizebox{\linewidth}{!}{
\begin{tabular}{lrrrr}
\toprule
Signal & 10\% & 25\% & 50\% & 75\% \\
\midrule
Repr.\ only      & $\mathbf{72.1\std{0.4}}$ & $\mathbf{74.5\std{0.3}}$ & $75.1\std{0.2}$ & $75.6\std{0.2}$ \\
Pred.\ only      & $70.3\std{0.5}$ & $73.2\std{0.4}$ & $74.8\std{0.3}$ & $75.4\std{0.2}$ \\
Combined         & $71.8\std{0.4}$ & $74.3\std{0.3}$ & $\mathbf{75.4\std{0.2}}$ & $\mathbf{75.7\std{0.1}}$ \\
\bottomrule
\end{tabular}}
\end{table}

\paragraph{F4: Image-level agreement cannot detect local annotation errors.}\label{sec:findings:rq5}

We test whether image-level FM agreement can detect annotation errors in
segmentation masks.
Across four benchmarks and three erosion levels (5\%, 10\%, 20\% of boundary
pixels), it cannot: AUROC sits at $0.50 \pm 0.01$ for every combination
(Table~\ref{tab:exp2_seg}).

\begin{table}[t]
\centering\small
\setlength{\tabcolsep}{6pt}
\caption{AUROC for boundary-erosion detection. All values are at chance,
regardless of dataset or erosion severity.}
\label{tab:exp2_seg}
\resizebox{\linewidth}{!}{
\begin{tabular}{@{}lrrr@{}}
\toprule
Dataset & 5\% & 10\% & 20\% \\
\midrule
Pascal Context & $0.505\std{0.012}$ & $0.502\std{0.009}$ & $0.499\std{0.011}$ \\
ADE20K         & $0.505\std{0.008}$ & $0.504\std{0.007}$ & $0.497\std{0.009}$ \\
COCO-Stuff     & $0.504\std{0.011}$ & $0.503\std{0.010}$ & $0.503\std{0.008}$ \\
LVIS           & $0.494\std{0.013}$ & $0.498\std{0.011}$ & $0.501\std{0.009}$ \\
\bottomrule
\end{tabular}}
\end{table}

Boundary erosion is a \emph{spatial} perturbation, but global pooling
collapses the feature map into a single vector, discarding the sub-image
detail where boundary errors reside.
Eroding the wall-to-floor boundary in a bedroom image does not change the
fact that the image is a bedroom; the pooled representation is essentially
unchanged.

\begin{figure}[t]
  \centering
  \includegraphics[width=\linewidth]{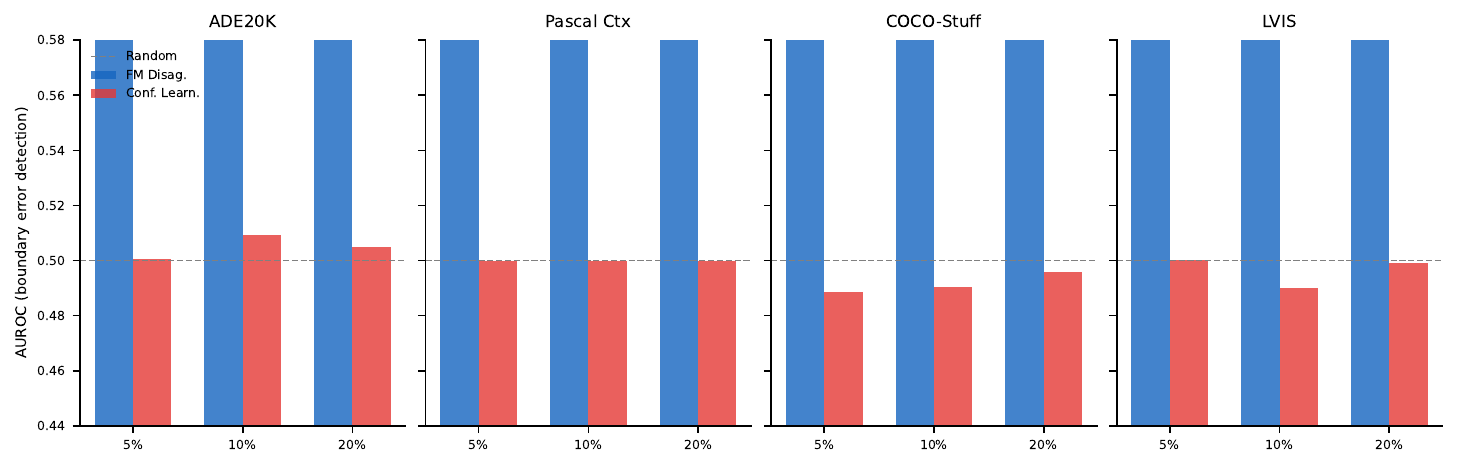}
  \caption{%
    \textbf{AUROC for boundary-erosion detection.}
    Blue: FM disagreement; red: Confident Learning (cross-validated,
    multiclass). Dashed: chance (0.50).
  }
  \label{fig:seg_baselines}
\end{figure}

To rule out a method-specific limitation, we also evaluate Confident
Learning~\cite{northcutt2021} (CL).
For each image we extract its dominant semantic category (the most frequent
pixel label in the clean mask), train a cross-validated multiclass logistic
probe on concatenated FM features to predict this category, and score each
sample by
\begin{equation}
  s_i^{\text{CL}} = 1 - \hat{p}(\hat{c}_i^{\text{mask}} \mid \mathbf{x}_i),
  \label{eq:cl_score}
\end{equation}
where $\hat{c}_i^{\text{mask}}$ is the dominant category and
$\hat{p}$ is the out-of-fold probability estimate.
The binary corrupted/clean label is used only at evaluation time (to compute
AUROC), not during training.
CL achieves AUROC $0.50 \pm 0.01$ across all conditions
(Figure~\ref{fig:seg_baselines}), identical to FM disagreement and to chance.
This is a genuine null: boundary erosion rarely changes which semantic
class dominates an image, so no image-level signal, however well-calibrated,
can detect it.

\finding{Image-level FM agreement is a semantic signal, not a spatial one.
Even Confident Learning, using real 60--182-way scene-category labels and
cross-validated probability estimates, fails identically
(AUROC\,$\approx$\,0.50).
Global pooling discards the spatial structure needed to sense boundary
errors; patch-level inter-FM agreement remains an open problem.}

\section{Discussion}
\label{sec:discussion}

\paragraph{Paradigm as the unit of representational identity.}
The near-perfect within-paradigm CKA is the single result that organises
everything else: homogeneous ensembles underperform because their
``disagreement'' is noise within a single effective representation, and the
difficulty correlation is moderate because even heterogeneous models share
some semantic overlap.
Why does paradigm gate identity so completely?
We hypothesise that the training objective, not capacity, determines which
image properties a model treats as signal versus noise.
A contrastive objective like DINOv2's rewards invariance to a fixed
augmentation set; any two networks trained under the same
augmentation-defined equivalence classes converge to the same invariances,
regardless of parameter count.
A reconstruction objective like MAE's rewards sensitivity to precisely the
pixel-level detail that contrastive augmentations discard.
Scale adds precision within a paradigm's subspace but cannot expand it.
F1b adds a qualification: among cross-paradigm pairs, the gain depends not
only on representational distance but also on solo model quality
(I-JEPA\,$+$\,CLIP, the best pair at $+4.5$\,pp, is not the most
CKA-distant).

\paragraph{Difficulty vs.\ coverage.}
F2 and F3 sit in apparent tension: disagreement indexes difficulty, yet
disagreement-based selection loses to coverage.
The two are reconciled once one recognises that label-efficient learning
requires the labelled set to \emph{cover} the full distribution, not to
concentrate on its hardest points.
A hybrid using k-center for coverage and FM disagreement to re-rank within
the diverse subset is a promising direction.

\paragraph{What the null result in F4 tells us.}
The segmentation finding does not mean FM features are uninformative about
annotation quality; it means that \emph{image-level} aggregation discards
the spatial resolution boundary errors require.
Even Confident Learning with real semantic-category labels cannot overcome
global pooling's information loss.
Patch-level inter-FM agreement is the natural next step.

\paragraph{The platonic representation hypothesis.}
Huh \etal~\cite{huh2024platonic} predict convergence toward a shared
statistical model of reality.
Our within-paradigm CKA $= 1.00$ is consistent \emph{within} a paradigm,
but cross-paradigm CKA remains as low as 0.05: today's models have settled into paradigm-specific local attractors rather than a single global one.

\paragraph{Limitations.}
We evaluate CKA on global (CLS-token) features; patch-level agreement would be needed for dense-prediction tasks.
Our difficulty correlations use linear probe accuracy as a proxy; human judgement data would provide more direct validation.
The five-model suite covers four paradigms, but newer objectives (flow matching, world-model pretraining) may differ.
All results use linear probing; nonlinear heads might shift the signal ordering.

\section{Conclusion}
\label{sec:conclusion}
This paper asks what agreement among vision foundation models actually
measures, and traces the practical consequences across ensemble design,
data-efficient learning, and annotation quality assessment.
Three findings emerge that, to the best of our knowledge, are new to the literature.
(1) \textit{Agreement is binary-gated by paradigm:}
It is commonly assumed that larger or more numerous models yield more diverse
representations.
We show this is wrong: within a paradigm, a $3.5\times$ parameter gap
produces \emph{zero} representational diversity (CKA $\approx 1.00$), while
cross-paradigm CKA drops to 0.05.
An exhaustive pairwise analysis (10 pairs $\times$ 4 datasets $\times$ 4
seeds) confirms that same-paradigm pairs always reduce accuracy while
cross-paradigm pairs improve it in 35 of 36 cases ($p = 1.1 \times 10^{-5}$).
The ensemble question is not \emph{how many models?}\ but \emph{how many
paradigms?}
(2) {\it Difficulty $\neq$ data-efficiency value:}
The intuition that hard samples are the most informative ones to label
underlies curriculum learning and many active-learning heuristics.
Our results show this intuition is catastrophically misleading at low label
budgets: EL2N drops to 33.6\% on CIFAR-100 at 10\% labels, below random
(73.7\%).
Difficulty-based selectors fill the labelled set with boundary cases and
leave common patterns unrepresented.
Coverage, not difficulty, is the binding constraint.
 (3) {\it Image-level agreement has a hard spatial resolution limit:}
Neither FM disagreement nor 
Confident Learning
can detect boundary erosion in segmentation masks (AUROC $\approx 0.50$).
This is information-theoretic: global pooling discards spatial details
that annotation errors inhabit, and no amount of calibration recovers it.

\paragraph{Actionable guidelines.}
\textbf{(i)}~Select ensemble members by paradigm diversity (CKA-greedy),
not by model count or scale.
\textbf{(ii)}~Label samples by geometric k-center coverage, not by
difficulty or disagreement.
\textbf{(iii)}~Audit spatial annotations at the patch level, not the image
level.

We do not propose a new model or training objective; our contribution is
empirical evidence that changes which models practitioners should combine
and how they should curate data.
These conclusions rest on five VFMs spanning four paradigms, eight datasets
(10 to 1{,}000 classes plus four segmentation benchmarks), over 680
probe-training runs, and systematic controls, all averaged over four seeds.

{
    \small
    \bibliographystyle{ieeenat_fullname}
    \bibliography{main}
}

\clearpage
\setcounter{page}{1}
\renewcommand{\thepage}{S\arabic{page}}
\maketitlesupplementary

\appendix

This supplement details the foundation models studied (Sec.~\ref{suppl:models}), full CKA and kNN matrices across all datasets (Sec.~\ref{suppl:cka}), pairwise complementarity results for all ten model pairs (Sec.~\ref{suppl:complementarity}), greedy model selection curves (Sec.~\ref{suppl:greedy}), solo probe accuracies (Sec.~\ref{suppl:solo}), the confident learning setup (Sec.~\ref{suppl:cl}), and additional qualitative analyzes (Secs.~\ref{suppl:qualitative}--\ref{suppl:qualitative_vis}).

\section{Foundation Models}
\label{suppl:models}

\begin{table}[ht]
\centering\small
\setlength{\tabcolsep}{5pt}
\caption{Foundation models used in this study.}
\label{tab:models}
\resizebox{\linewidth}{!}{%
\begin{tabular}{llll}
\toprule
Model & Paradigm & Architecture & Params \\
\midrule
DINOv2-B~\cite{oquab2023dinov2} & Discriminative SSL & ViT-B/14 & 86M \\
DINOv2-L~\cite{oquab2023dinov2} & Discriminative SSL & ViT-L/14 & 307M \\
MAE~\cite{he2022mae}      & Generative SSL     & ViT-B/16 & 86M  \\
I-JEPA~\cite{assran2023ijepa}   & Joint-emb.\ pred.  & ViT-H/14 & 632M \\
CLIP~\cite{radford2021clip}     & Language-supervised & ViT-B/32 & 151M \\
\bottomrule
\end{tabular}}
\end{table}

\section{Full CKA and kNN Matrices Across All Datasets}
\label{suppl:cka}

The main paper reports CKA on CIFAR-100 (Figure~1(a)).
Here we provide the complete pairwise CKA and kNN Jaccard matrices for all
four classification datasets.
The pattern is consistent: same-paradigm CKA $\geq 0.99$, cross-paradigm CKA
ranges from 0.04 to 0.59, and kNN Jaccard mirrors CKA but with sharper
contrasts.

\begin{table}[ht]
\centering\small
\setlength{\tabcolsep}{4pt}
\caption{Pairwise CKA across all four classification datasets. Model order:
DINOv2-B, DINOv2-L, MAE, I-JEPA, CLIP.}
\label{tab:suppl_cka}
\resizebox{\linewidth}{!}{%
\begin{tabular}{l|rrrrr|rrrrr}
\toprule
& \multicolumn{5}{c|}{\textbf{CIFAR-10}} & \multicolumn{5}{c}{\textbf{CIFAR-100}} \\
& Dv2-B & Dv2-L & MAE & JEPA & CLIP & Dv2-B & Dv2-L & MAE & JEPA & CLIP \\
\midrule
Dv2-B & 1.00 & 1.00 & 0.18 & 0.48 & 0.59 & 1.00 & 1.00 & 0.14 & 0.40 & 0.47 \\
Dv2-L & 1.00 & 1.00 & 0.19 & 0.48 & 0.59 & 1.00 & 1.00 & 0.14 & 0.40 & 0.48 \\
MAE   & 0.18 & 0.19 & 1.00 & 0.28 & 0.27 & 0.14 & 0.14 & 1.00 & 0.14 & 0.17 \\
JEPA  & 0.48 & 0.48 & 0.28 & 1.00 & 0.51 & 0.40 & 0.40 & 0.14 & 1.00 & 0.42 \\
CLIP  & 0.59 & 0.59 & 0.27 & 0.51 & 1.00 & 0.47 & 0.48 & 0.17 & 0.42 & 1.00 \\
\midrule
& \multicolumn{5}{c|}{\textbf{ImageNet-100}} & \multicolumn{5}{c}{\textbf{ImageNet-1K}} \\
& Dv2-B & Dv2-L & MAE & JEPA & CLIP & Dv2-B & Dv2-L & MAE & JEPA & CLIP \\
\midrule
Dv2-B & 1.00 & 1.00 & 0.05 & 0.43 & 0.43 & 1.00 & 1.00 & 0.04 & 0.27 & 0.32 \\
Dv2-L & 1.00 & 1.00 & 0.05 & 0.43 & 0.43 & 1.00 & 1.00 & 0.04 & 0.27 & 0.32 \\
MAE   & 0.05 & 0.05 & 1.00 & 0.10 & 0.08 & 0.04 & 0.04 & 1.00 & 0.09 & 0.09 \\
JEPA  & 0.43 & 0.43 & 0.10 & 1.00 & 0.45 & 0.27 & 0.27 & 0.09 & 1.00 & 0.35 \\
CLIP  & 0.43 & 0.43 & 0.08 & 0.45 & 1.00 & 0.32 & 0.32 & 0.09 & 0.35 & 1.00 \\
\bottomrule
\end{tabular}}
\end{table}

\begin{table}[ht]
\centering\small
\setlength{\tabcolsep}{4pt}
\caption{Pairwise kNN Jaccard similarity ($k=20$) across all four datasets.
Same-paradigm overlap (0.93--0.99) vs.\ cross-paradigm (0.01--0.34) mirrors
CKA but with sharper contrast.}
\label{tab:suppl_knn}
\resizebox{\linewidth}{!}{%
\begin{tabular}{l|rrrrr|rrrrr}
\toprule
& \multicolumn{5}{c|}{\textbf{CIFAR-10}} & \multicolumn{5}{c}{\textbf{CIFAR-100}} \\
& Dv2-B & Dv2-L & MAE & JEPA & CLIP & Dv2-B & Dv2-L & MAE & JEPA & CLIP \\
\midrule
Dv2-B & 1.00 & 0.93 & 0.01 & 0.10 & 0.07 & 1.00 & 0.94 & 0.02 & 0.12 & 0.10 \\
Dv2-L & 0.93 & 1.00 & 0.01 & 0.10 & 0.07 & 0.94 & 1.00 & 0.02 & 0.12 & 0.10 \\
MAE   & 0.01 & 0.01 & 1.00 & 0.02 & 0.02 & 0.02 & 0.02 & 1.00 & 0.02 & 0.02 \\
JEPA  & 0.10 & 0.10 & 0.02 & 1.00 & 0.06 & 0.12 & 0.12 & 0.02 & 1.00 & 0.08 \\
CLIP  & 0.07 & 0.07 & 0.02 & 0.06 & 1.00 & 0.10 & 0.10 & 0.02 & 0.08 & 1.00 \\
\midrule
& \multicolumn{5}{c|}{\textbf{ImageNet-100}} & \multicolumn{5}{c}{\textbf{ImageNet-1K}} \\
& Dv2-B & Dv2-L & MAE & JEPA & CLIP & Dv2-B & Dv2-L & MAE & JEPA & CLIP \\
\midrule
Dv2-B & 1.00 & 0.99 & 0.02 & 0.34 & 0.28 & 1.00 & 0.98 & 0.02 & 0.18 & 0.19 \\
Dv2-L & 0.99 & 1.00 & 0.02 & 0.34 & 0.28 & 0.98 & 1.00 & 0.02 & 0.18 & 0.20 \\
MAE   & 0.02 & 0.02 & 1.00 & 0.03 & 0.02 & 0.02 & 0.02 & 1.00 & 0.03 & 0.02 \\
JEPA  & 0.34 & 0.34 & 0.03 & 1.00 & 0.23 & 0.18 & 0.18 & 0.03 & 1.00 & 0.14 \\
CLIP  & 0.28 & 0.28 & 0.02 & 0.23 & 1.00 & 0.19 & 0.20 & 0.02 & 0.14 & 1.00 \\
\bottomrule
\end{tabular}}
\end{table}

Two patterns are worth highlighting beyond the main-paper discussion.
First, cross-paradigm CKA \emph{decreases} as the number of classes grows:
DINOv2-B vs.\ CLIP is 0.59 on CIFAR-10 but 0.32 on ImageNet-1K.
More fine-grained discrimination amplifies paradigm-specific biases, widening
the representational gap.
Second, kNN Jaccard is even more discriminative than CKA:
DINOv2-B vs.\ MAE shares only 1--2\% of nearest neighbours, yet their CKA
is still 0.05--0.18.
This means the two models retrieve almost entirely disjoint neighbourhood
sets, a more concrete measure of what ``different representations'' means
in practice.

\section{Complete Pairwise Complementarity Results}
\label{suppl:complementarity}

Table~\ref{tab:suppl_all_pairs} extends Table~5 of the main paper to show
all 10 model pairs with both absolute probe accuracy and marginal gain.

\begin{table}[ht]
\centering\small
\setlength{\tabcolsep}{2.5pt}
\caption{Complete pairwise probe results: absolute accuracy (\%) and marginal
gain $\Delta$ (pp) over the better solo model (mean over 4 seeds).
Same-paradigm pair in grey.}
\label{tab:suppl_all_pairs}
\resizebox{\linewidth}{!}{%
\begin{tabular}{l rr crr crr crr}
\toprule
& \multicolumn{2}{c}{CIFAR-10} && \multicolumn{2}{c}{CIFAR-100} && \multicolumn{2}{c}{IN-100} && \multicolumn{2}{c}{IN-1K} \\
\cmidrule(lr){2-3} \cmidrule(lr){5-6} \cmidrule(lr){7-8} \cmidrule(lr){9-10}
Pair & Acc & $\Delta$ && Acc & $\Delta$ && Acc & $\Delta$ && Acc & $\Delta$ \\
\midrule
\rowcolor{gray!15}
Dv2-B\,$+$\,Dv2-L & 93.8 & $-0.6$ && 77.8 & $-0.9$ && 93.4 & $-0.4$ && 78.2 & $-1.4$ \\
Dv2-B\,$+$\,MAE    & 94.4 & $+0.0$ && 79.1 & $+0.4$ && 94.0 & $+0.2$ && 79.8 & $+0.1$ \\
Dv2-B\,$+$\,I-JEPA & 95.0 & $+0.6$ && 80.1 & $+1.4$ && 94.1 & $+0.4$ && 79.7 & $\pm 0.0$ \\
Dv2-B\,$+$\,CLIP   & 94.8 & $+0.5$ && 79.8 & $+1.1$ && 94.4 & $+0.7$ && 80.3 & $+0.7$ \\
Dv2-L\,$+$\,MAE    & 94.4 & $+0.2$ && 79.2 & $+0.5$ && 94.0 & $+0.3$ && 79.8 & $+0.2$ \\
Dv2-L\,$+$\,I-JEPA & 95.0 & $+0.8$ && 80.1 & $+1.4$ && 94.1 & $+0.4$ && 79.7 & $+0.1$ \\
Dv2-L\,$+$\,CLIP   & 94.9 & $+0.7$ && 79.8 & $+1.1$ && 94.4 & $+0.7$ && 80.3 & $+0.7$ \\
MAE\,$+$\,I-JEPA   & 90.2 & $+0.4$ && 69.8 & $+0.6$ && 90.0 & $+0.0$ && 76.9 & $+0.1$ \\
MAE\,$+$\,CLIP     & 86.0 & $+0.9$ && 66.3 & $+1.7$ && 90.3 & $+0.6$ && 75.3 & $+1.7$ \\
\textbf{I-JEPA\,$+$\,CLIP} & \textbf{91.8} & $\mathbf{+2.0}$ && \textbf{73.8} & $\mathbf{+4.5}$ && \textbf{91.9} & $\mathbf{+1.9}$ && \textbf{78.4} & $\mathbf{+1.6}$ \\
\bottomrule
\end{tabular}}
\end{table}

Several patterns are worth noting.
First, the DINOv2-B/L pair is the \emph{only} pair that never yields
positive $\Delta$; it is negative on every dataset, with the loss increasing
from $-0.4$\,pp on ImageNet-100 to $-1.4$\,pp on ImageNet-1K.
This is consistent with perfect CKA: concatenating identical representations
doubles the input dimension without adding information, and the regularisation
overhead slightly hurts.
Second, DINOv2-B and DINOv2-L produce nearly identical pair-level results when
combined with the same partner (e.g.\ Dv2-B$+$I-JEPA vs.\ Dv2-L$+$I-JEPA
differ by $\leq 0.2$\,pp on every dataset), further confirming that scale
within the DINOv2 family is invisible to downstream probes.
Third, the I-JEPA$+$CLIP pair is the best despite neither model being the
strongest solo performer (both trail DINOv2-B by 5--15\,pp depending on
the dataset), showing that complementarity is about combining \emph{different}
strengths rather than amplifying the \emph{same} strength.

\section{Greedy Model Selection: Full Results}
\label{suppl:greedy}

Table~\ref{tab:suppl_greedy} shows the model addition order and probe accuracy
at each step for the three greedy strategies on each dataset.

\begin{table}[ht]
\centering\small
\setlength{\tabcolsep}{3pt}
\caption{Greedy model selection: accuracy (\%) at each ensemble size $k$.
CKA-greedy adds the most representationally distant model first; worst-first
adds the most similar.}
\label{tab:suppl_greedy}
\resizebox{\linewidth}{!}{%
\begin{tabular}{ll rrrrr}
\toprule
Dataset & Strategy & $k{=}1$ & $k{=}2$ & $k{=}3$ & $k{=}4$ & $k{=}5$ \\
\midrule
\multirow{3}{*}{CIFAR-10}
  & CKA-greedy  & 94.4 & 94.4 & 95.0 & 95.3 & 94.8 \\
  & Worst-first & 94.4 & 93.8 & 94.5 & 94.8 & 94.8 \\
  & Random      & 94.4 & 94.4 & 94.2 & 94.6 & 94.8 \\
\addlinespace[2pt]
\multirow{3}{*}{CIFAR-100}
  & CKA-greedy  & 78.7 & 79.2 & 80.1 & 79.8 & 79.2 \\
  & Worst-first & 78.7 & 77.8 & 79.8 & 79.8 & 79.2 \\
  & Random      & 78.7 & 78.0 & 78.3 & 78.7 & 79.2 \\
\addlinespace[2pt]
\multirow{3}{*}{IN-100}
  & CKA-greedy  & 93.8 & 94.0 & 94.4 & 94.2 & 93.9 \\
  & Worst-first & 93.8 & 93.4 & 94.1 & 94.2 & 93.9 \\
  & Random      & 93.8 & 93.5 & 93.6 & 93.8 & 93.9 \\
\bottomrule
\end{tabular}}
\end{table}

The CKA-greedy advantage is most pronounced at $k{=}2$, where the choice of
the \emph{first} partner model matters most.
By $k{=}5$ all strategies converge because every model is included.
ImageNet-1K greedy results were not computed due to the computational cost of
training probes on 1.28M samples with increasingly large concatenated feature
vectors across three orderings and four seeds.

\section{Solo Model Accuracy Across All Datasets}
\label{suppl:solo}

\begin{table}[ht]
\centering\small
\setlength{\tabcolsep}{3pt}
\caption{Solo linear probe accuracy (\%) per model and dataset (mean $\pm$ std, 4 seeds).}
\label{tab:suppl_solo}
\begin{tabular}{lrrrr}
\toprule
Model & C-10 & C-100 & IN-100 & IN-1K \\
\midrule
DINOv2-B & $94.4\pm 0.1$ & $78.7\pm 0.0$ & $93.8\pm 0.1$ & $79.7\pm 0.0$ \\
DINOv2-L & $94.2\pm 0.0$ & $78.7\pm 0.0$ & $93.7\pm 0.1$ & $79.6\pm 0.0$ \\
MAE      & $71.0\pm 0.0$ & $43.6\pm 0.1$ & $76.8\pm 0.0$ & $62.2\pm 0.0$ \\
I-JEPA   & $89.7\pm 0.0$ & $69.3\pm 0.1$ & $89.9\pm 0.0$ & $76.8\pm 0.0$ \\
CLIP     & $85.0\pm 0.0$ & $64.6\pm 0.1$ & $89.7\pm 0.0$ & $73.6\pm 0.0$ \\
\bottomrule
\end{tabular}
\end{table}

DINOv2-B and DINOv2-L achieve nearly identical accuracy on every dataset
despite the 3.5$\times$ parameter gap, consistent with their CKA $\approx 1.00$.
MAE is the weakest solo performer on all datasets, reflecting the fact that
pixel reconstruction alone does not optimise for discriminative features.
Yet MAE is a valuable ensemble partner precisely \emph{because} it captures
complementary information (texture, local statistics) that the other
paradigms discard.

\section{Confident Learning Setup}
\label{suppl:cl}

Confident Learning (CL)~\cite{northcutt2021} detects label noise by finding
samples where the model's predicted class distribution disagrees with the
given annotation.
We adapt it to the segmentation setting as follows.
For each image we extract its \emph{dominant semantic category}: the most
frequent valid pixel label in the original, uncorrupted segmentation mask
(e.g.\ one of 119 ADE20K categories, 60 Pascal Context categories).
We then train a cross-validated multiclass logistic probe on the concatenated
FM features ($\mathbf{x}_i \in \mathbb{R}^{3840}$ from all five models)
to predict this category, obtaining out-of-fold probability estimates
$\hat{p}(c \mid \mathbf{x}_i)$ for every image.
The CL anomaly score is
\begin{equation}
  s_i^{\text{CL}} = 1 - \hat{p}(\hat{c}_i^{\text{mask}} \mid \mathbf{x}_i),
\end{equation}
where $\hat{c}_i^{\text{mask}}$ is the dominant category read from image $i$'s
mask.
A high score means the FM features suggest a different scene category than
what the mask indicates.
Crucially, the binary corrupted/clean label is used \emph{only} at evaluation
time (to compute AUROC); it plays no role in training the probe or computing
the score.

\section{Qualitative Observations}
\label{suppl:qualitative}

Figure~1 of the main paper (the qualitative projections figure) shows PCA
projections of kNN neighbourhoods for individual query images.
Two qualitative observations are worth expanding on.

\begin{figure*}[t]
  \centering
  \includegraphics[width=\linewidth]{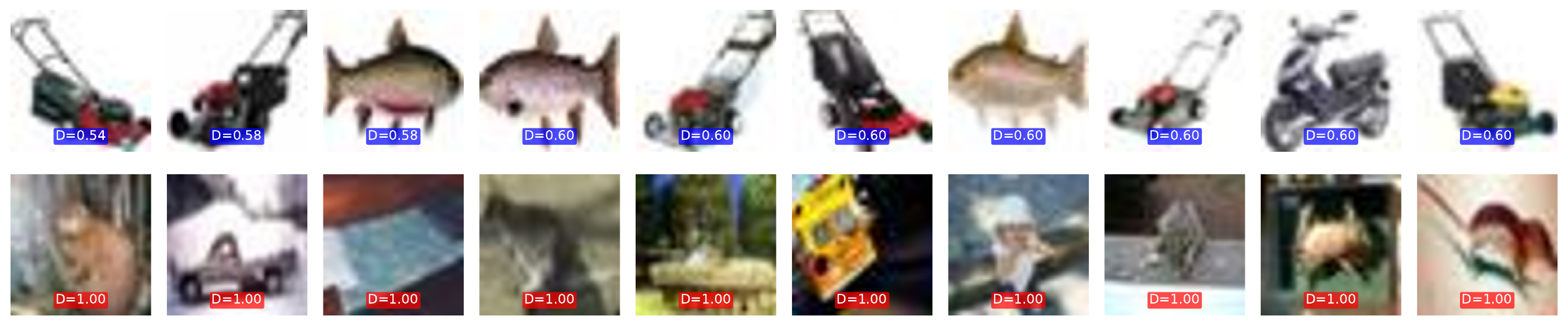}
  \caption{%
    \textbf{Images that models agree on (top) vs.\ disagree on (bottom),
    CIFAR-100 test set.}
    Each image is annotated with its disagreement score $D$
    (0 = perfect agreement, 1 = no shared neighbours).
    High-agreement images are canonical exemplars; high-disagreement images
    are ambiguous or atypical.
  }
  \label{fig:suppl_agree_disagree}
\end{figure*}

\paragraph{Easy queries produce universal neighbourhoods.}
For semantically unambiguous images (e.g.\ a dog at a dog show, a clearly
labelled digit), all five models retrieve almost identical sets of neighbours.
The PCA projection shows all model colours collapsing into a single cluster,
and the retrieved images are near-duplicates.
This is consistent with the moderate positive CKA we observe even for
cross-paradigm pairs ($0.27$--$0.59$ on CIFAR-10): there is a shared
``semantic core'' that all paradigms capture, corresponding to the
easy samples that every model agrees on.

\paragraph{Hard queries reveal paradigm-specific biases.}
For ambiguous or atypical images (fine-grained species, unusual viewpoints,
objects in uncommon contexts), the five neighbourhoods scatter into
distinct clusters in the PCA projection.
DINOv2 models (both B and L) always cluster together, confirming the
CKA $= 1.00$ result at the individual-sample level, while MAE neighbours
tend to be visually dissimilar but texturally related, and CLIP neighbours
are often semantically related via language (e.g.\ different views of
the same concept that would share a caption).
These qualitative patterns are fully consistent with the quantitative
findings: paradigm gates agreement, and the nature of disagreement on hard
samples is informative about what each paradigm's objective prioritises.

\section{Qualitative Visualizations}
\label{suppl:qualitative_vis}

This section provides visual evidence that grounds the paper's quantitative
findings in actual images and feature-space geometry.

\subsection{What Do Models Agree and Disagree On?}

Figure~\ref{fig:suppl_agree_disagree} shows CIFAR-100 test images ranked by
inter-FM disagreement (mean pairwise kNN Jaccard, $k{=}20$).
High-agreement images (top row) tend to be canonical, well-lit exemplars of
their class: all five models retrieve nearly identical neighbourhoods for
them.
High-disagreement images (bottom row) are visually ambiguous, atypical, or
occupy boundaries between fine-grained categories where paradigm-specific
biases diverge.

\subsection{Disagreement in Feature Space}

\begin{figure}[t]
  \centering
  \includegraphics[width=\linewidth]{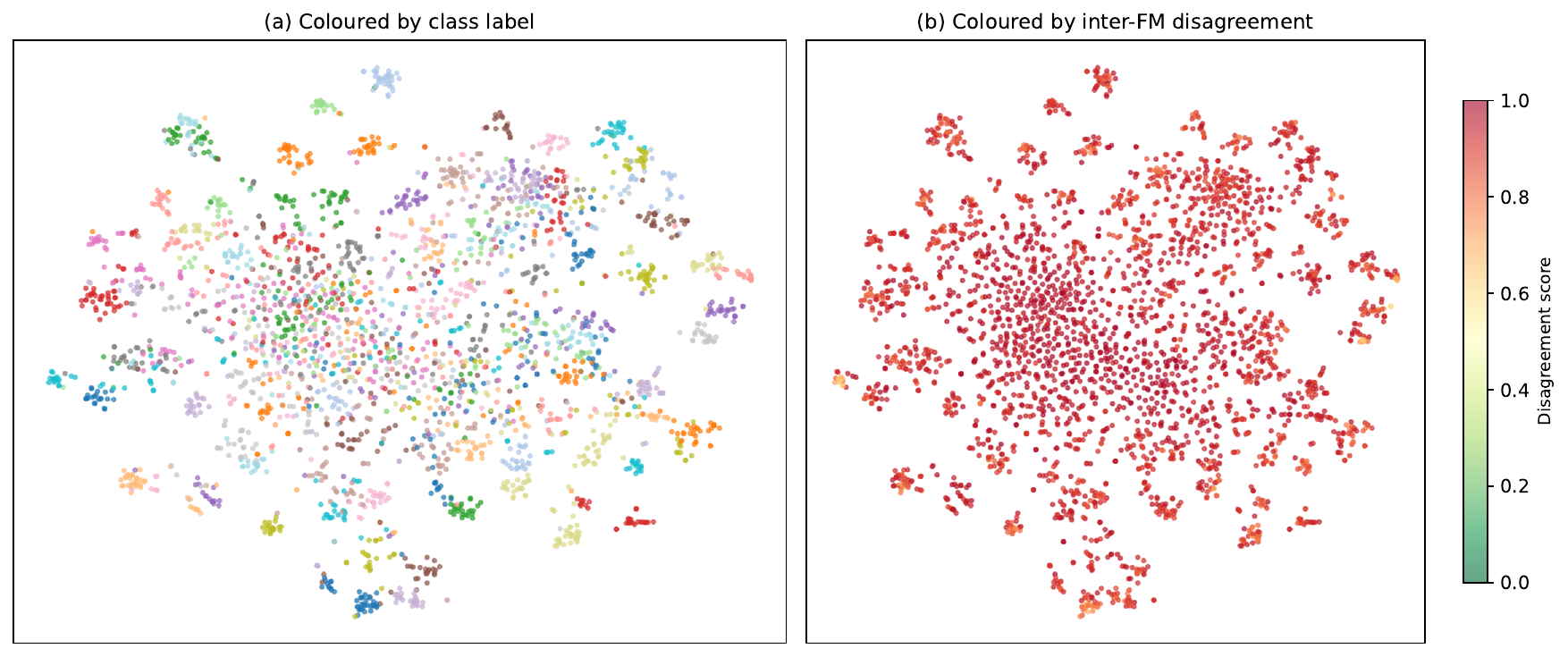}
  \caption{%
    \textbf{t-SNE of DINOv2-B features (CIFAR-100, 3{,}000 samples).}
    \textbf{(a)}~Coloured by class label.
    \textbf{(b)}~Coloured by inter-FM disagreement (red = high, green = low).
    High-disagreement samples concentrate at class boundaries and in sparse
    regions, consistent with F2.
  }
  \label{fig:suppl_tsne}
\end{figure}

Figure~\ref{fig:suppl_tsne} projects 3{,}000 CIFAR-100 test images into
2-D via t-SNE on DINOv2-B features.
Panel~(a) colours points by class label; panel~(b) colours the same points
by inter-FM disagreement score.
The disagreement overlay reveals that high-disagreement samples (red) cluster
at class boundaries and in sparse regions of the embedding, precisely where
paradigm-specific biases cause the models to organise images differently.
Low-disagreement samples (green) sit in dense, well-separated class clusters.

\begin{figure}[t]
  \centering
  \includegraphics[width=\linewidth]{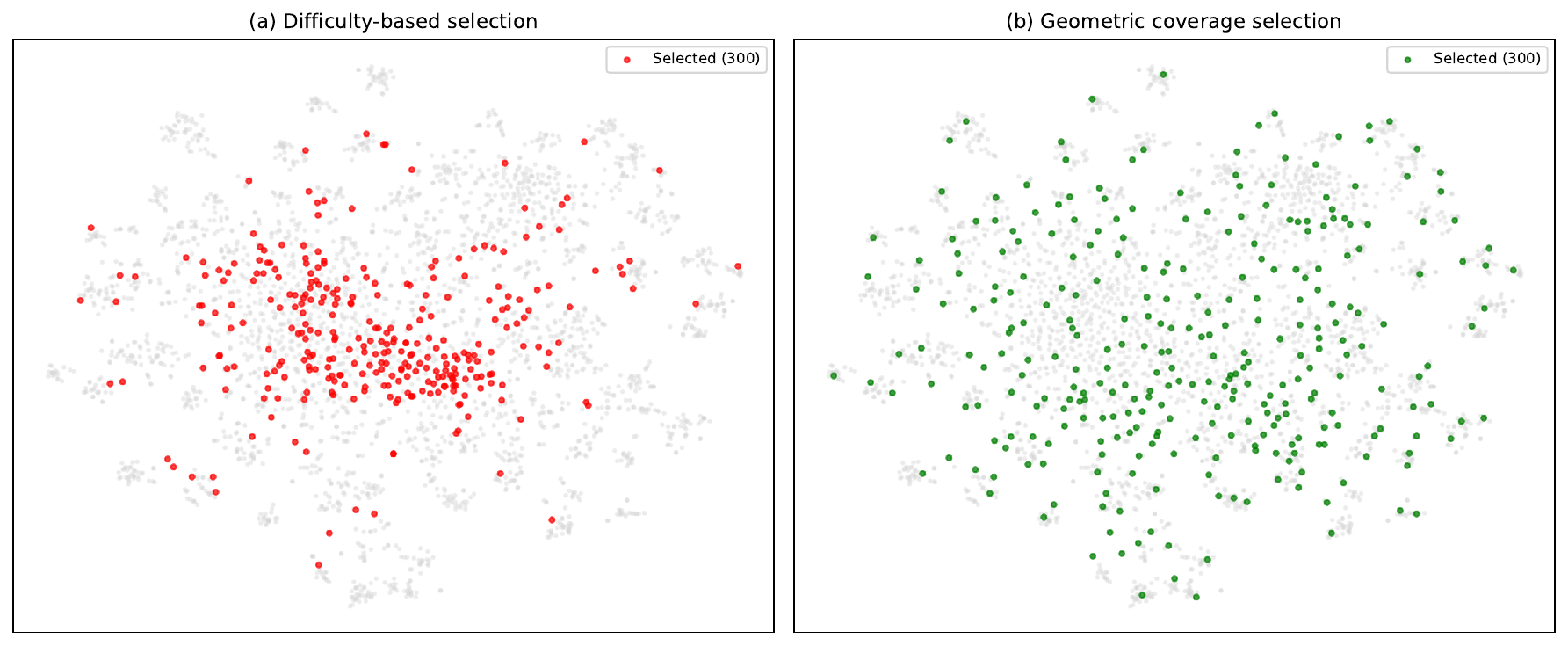}
  \caption{%
    \textbf{Sample selection at 10\% budget (CIFAR-100, 3{,}000 samples,
    t-SNE of DINOv2-B features).}
    \textbf{(a)}~Difficulty-based: selects highest-disagreement samples
    (red), which cluster at boundaries.
    \textbf{(b)}~Geometric k-center coverage: distributes selected
    samples (green) uniformly, covering the full representation space.
  }
  \label{fig:suppl_selection}
\end{figure}

\begin{figure*}[t]
  \centering
  \includegraphics[width=\linewidth]{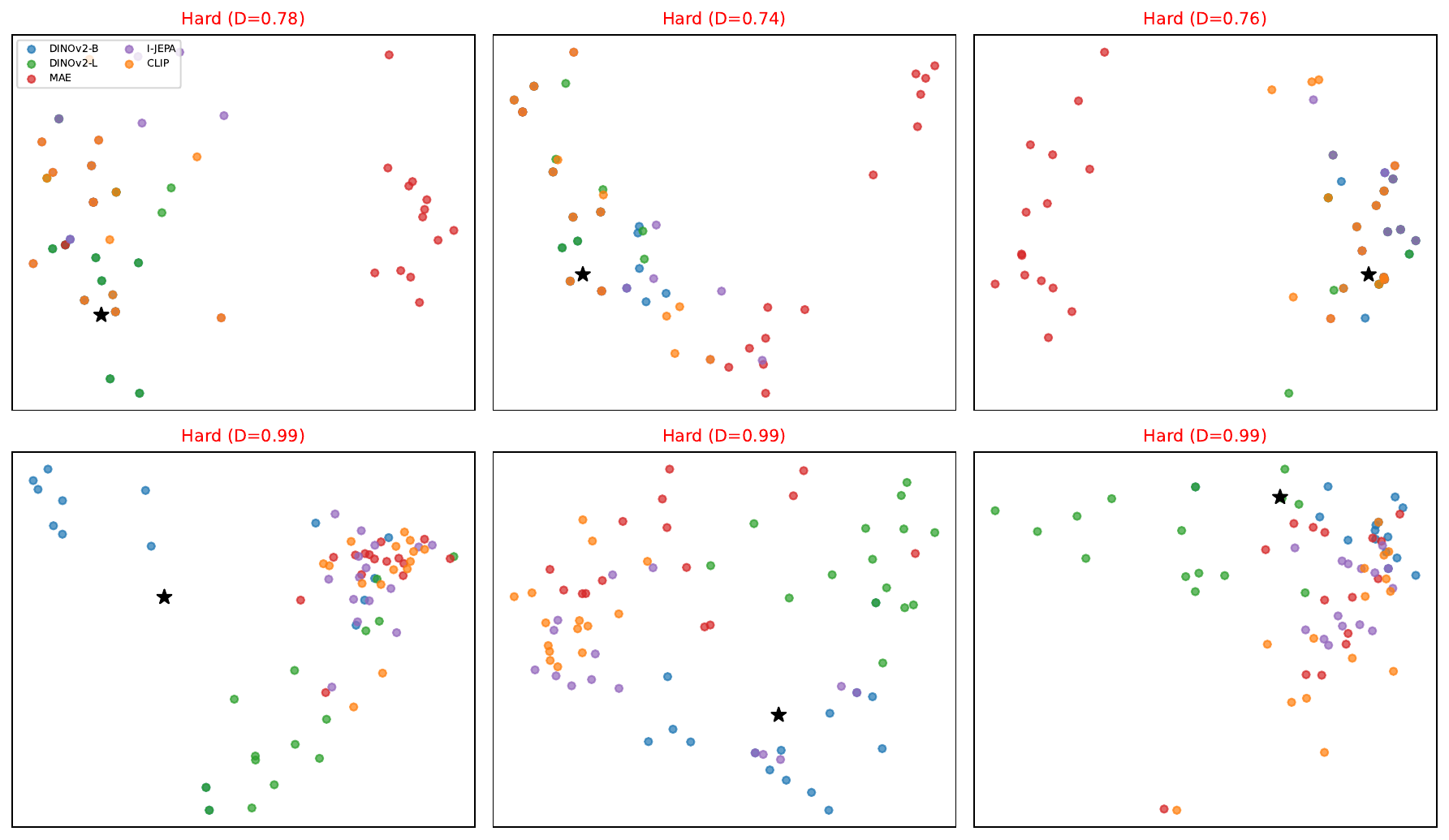}
  \caption{%
    \textbf{PCA of per-model kNN neighbourhoods (CIFAR-100).}
    Star = query image; coloured dots = each model's top-15 neighbours,
    projected onto PCA of DINOv2-B features.
    Easy queries (low $D$): all colours overlap.
    Hard queries (high $D$): colours separate by paradigm.
  }
  \label{fig:suppl_pca}
\end{figure*}

\subsection{Coverage vs.\ Difficulty Selection}

Figure~\ref{fig:suppl_selection} visualises which samples each strategy
selects at a 10\% label budget on CIFAR-100.
Difficulty-based selection (panel~a, red) concentrates selected points at
class boundaries, leaving large interior regions of the representation space
without any labelled anchor.
Geometric k-center coverage (panel~b, green) distributes selected points
uniformly throughout the space, ensuring that every region has at least
one representative.
This spatial pattern directly explains why coverage outperforms difficulty
in Table~5 of the main paper: label efficiency requires the labelled set
to represent the full data distribution, not to oversample its hardest
regions.

\subsection{Per-Model Neighbourhood Projections}

Figure~\ref{fig:suppl_pca} extends the PCA neighbourhood analysis from
Figure~1 of the main paper.
For six query images (three easy, three hard), we project each model's
top-15 neighbours onto the first two principal components of DINOv2-B's
feature space.
On easy queries (low disagreement), all five model colours overlap into a
single cluster.
On hard queries, the colours separate into paradigm-specific groups:
DINOv2-B and DINOv2-L always co-locate (confirming CKA~$= 1.00$ at the
individual-sample level), while MAE, I-JEPA, and CLIP each retrieve
different regions of the space.

\subsection{Retrieval Gallery}

\begin{figure*}[t]
  \centering
  \includegraphics[width=\linewidth]{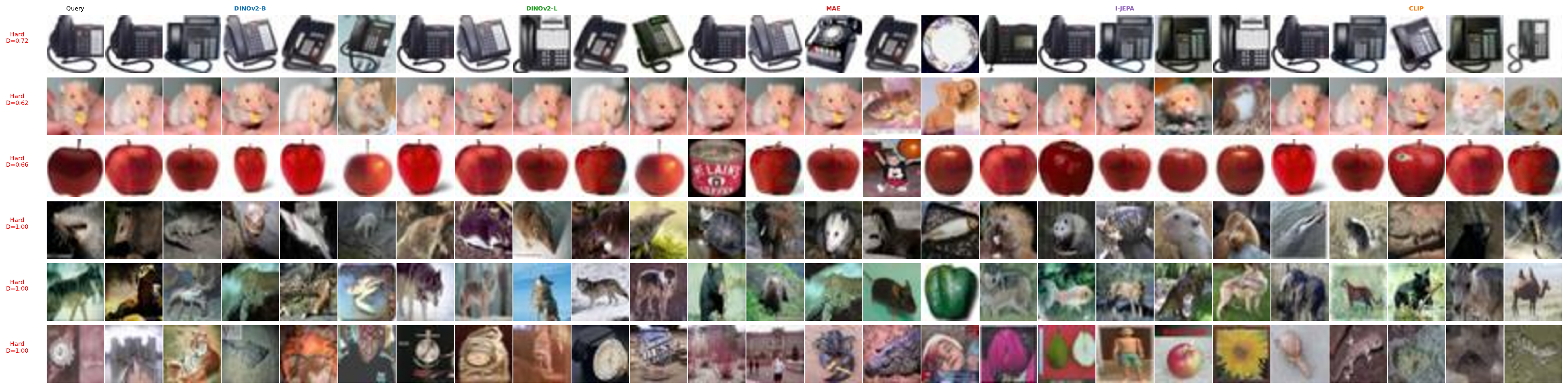}
  \caption{%
    \textbf{Top-5 kNN retrieval per model (CIFAR-100).}
    Rows 1--3: easy queries (low disagreement $D$);
    rows 4--6: hard queries (high $D$).
    Left column: query image.
    Remaining columns: top-5 neighbours per model, colour-coded by model.
  }
  \label{fig:suppl_retrieval}
\end{figure*}

Figure~\ref{fig:suppl_retrieval} shows top-5 retrieved neighbours for six
query images (three easy, three hard) across all five models.
On easy queries, the retrieved images are near-duplicates regardless of
model.
On hard queries, each model retrieves visually distinct neighbours,
reflecting the paradigm-specific features it emphasises: DINOv2 retrieves
semantically similar images, MAE retrieves texturally similar ones, and
CLIP retrieves images that share a conceptual description.

\subsection{Boundary Erosion Examples}

\begin{figure*}[t]
  \centering
  \includegraphics[width=\linewidth]{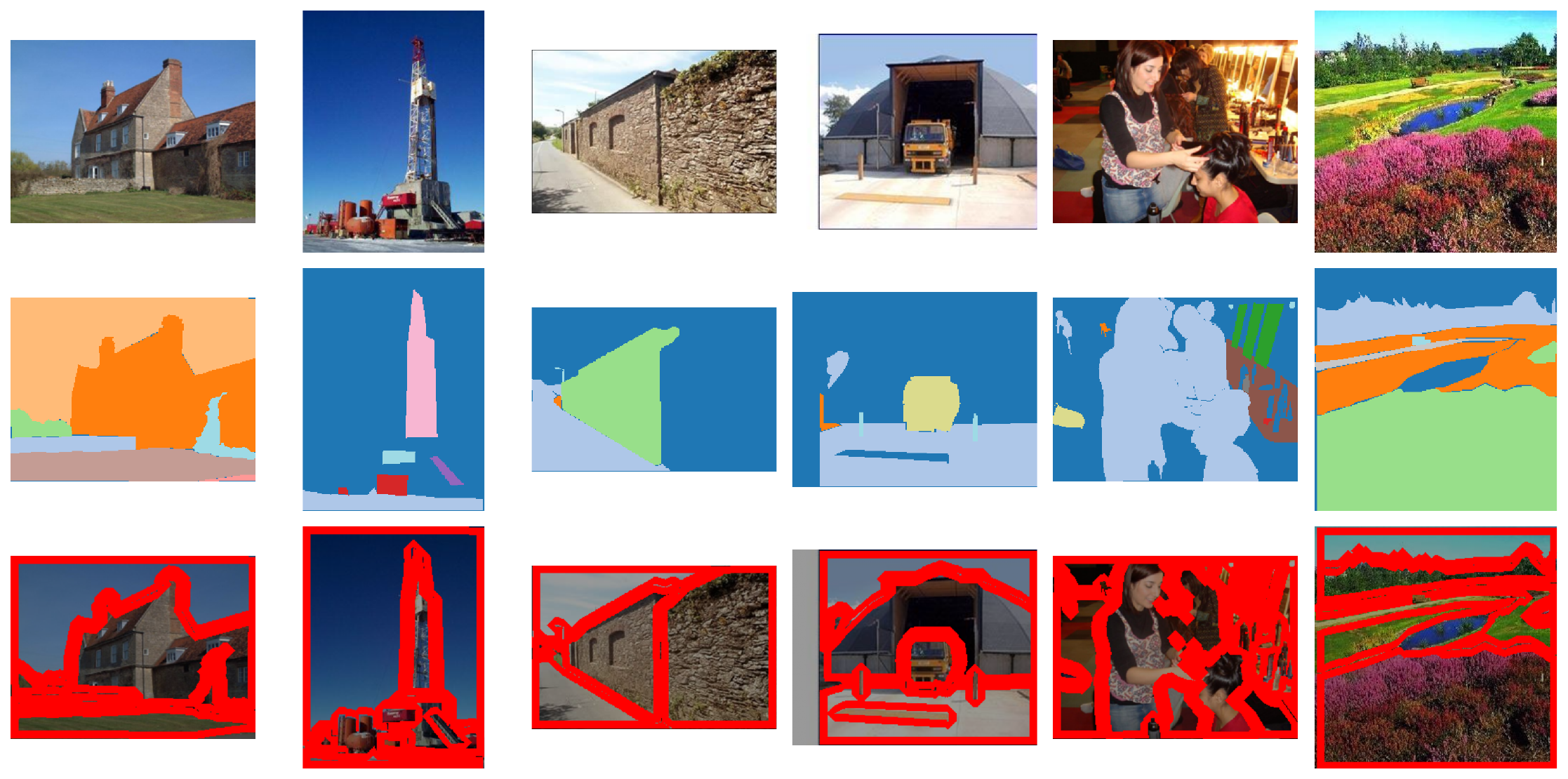}
  \caption{%
    \textbf{Boundary erosion examples (ADE20K).}
    Row~1: input images.
    Row~2: clean segmentation masks.
    Row~3: image overlay with eroded boundary pixels in red.
    The corruption is local and spatial; globally-pooled features cannot
    distinguish clean from eroded images (AUROC~$= 0.50$).
  }
  \label{fig:suppl_erosion}
\end{figure*}

Figure~\ref{fig:suppl_erosion} shows ADE20K images with clean segmentation
masks alongside the same masks after 20\% boundary erosion.
The eroded boundaries (highlighted in red in the overlay) represent the type
of spatial annotation error that image-level FM agreement cannot detect
(F4, AUROC~$= 0.50$).
The key insight is visual: the erosion changes pixels at object boundaries
but leaves the overall scene composition unchanged.
Because global pooling averages features over the entire image, the pooled
representation of a bedroom with slightly eroded wall-to-floor boundaries
is essentially identical to one with clean boundaries.

\end{document}